\documentclass[letterpaper,journal]{IEEEtran}
\usepackage{amsmath,amsfonts,amssymb}
\usepackage{array}
\usepackage[caption=false,font=normalsize,labelfont=sf,textfont=sf]{subfig}
\usepackage{textcomp}
\usepackage{stfloats}
\usepackage{url}
\usepackage{verbatim}
\usepackage{graphicx}
\usepackage{cite}
\usepackage{newfloat}
\usepackage{listings}
\usepackage{diagbox}
\usepackage{comment}
\usepackage{bm}
\usepackage{booktabs}
\usepackage{multirow}                 
\usepackage{multicol}                 
\usepackage{multirow}                
\usepackage{float}                    
\usepackage{makecell}                 
\usepackage{booktabs}                 
\usepackage{color}
\usepackage{colortbl}
\usepackage{xcolor}
\definecolor{TableCyan}{RGB}{218,236,244}
\colorlet{BLUE}{blue}
\colorlet{ORANGE}{orange}
\colorlet{RED}{red}
\colorlet{GREEN}{green}
\usepackage[normalem]{ulem}
\usepackage{CJKutf8}
\usepackage[abs]{overpic}
\usepackage[linesnumbered,ruled,vlined]{algorithm2e}
\usepackage{bbm}
\usepackage{dsfont}
\usepackage{hyperref}
\usepackage{balance}

\begin{document}
\def\eg{\emph{e.g.},}
\def\etal{\emph{et al.}}
\def\ie{\emph{i.e.},}
\def\etc{\emph{etc.}}
\def\wrt{\emph{w.r.t.}}
\def\vs{\emph{vs.}}
\newcommand{\cmark}{\ensuremath{\checkmark}}
\newif\ifhascitations
\let\originalcite\cite
\renewcommand{\cite}[2][]{%
  \global\hascitationstrue
  \if\relax\detokenize{#1}\relax
    \originalcite{#2}%
  \else
    \originalcite[#1]{#2}%
  \fi
}

\title{Event-Level Tiny Object Segmentation with\\ History-Guided Local Cue Consolidation}

\author{Zikun~Zhou,
        Ziwen~Jiang,
        Xiaohuan~Lu,
        Xinyi~Zhuang,
        Lin~Gao,
        and Hongpeng~Wang
\thanks{
    Zikun Zhou, Xinyi Zhuang, and Lin Gao are with the School of Information Science and Technology, Harbin Institute of Technology, Shenzhen, China. Ziwen Jiang and Hongpeng Wang are with the School of Computer Science and Technology, Harbin Institute of Technology, Shenzhen, China. Xiaohuan Lu is with the College of Big Data and Information Engineering, Guizhou University, China. Hongpeng Wang is also with Pengcheng Laboratory, Shenzhen, China.
    Lin Gao and Hongpeng Wang are the corresponding authors (gaol@hit.edu.cn, wanghp@hit.edu.cn).
    }
}


\maketitle

\begin{abstract}
Event cameras with microsecond temporal resolution and high dynamic range are well suited for tiny object perception. Nevertheless, segmenting tiny objects at the event level remains challenging since foreground events are extremely sparse among abundant background and noise responses. Existing segmentation algorithms commonly aggregate events into voxel-like representations or serialize raw events into global temporal sequences, which may blur fine-grained event structures or couple target events with spatially distant distractors. Moreover, they do not fully exploit target motion continuity in their spatiotemporal modeling. In this paper, we propose History-guided Local Cue Consolidation (HLC$^2$), a window-level causal framework for event-level tiny object segmentation. The core idea is to exploit two properties of flying tiny objects derived from motion continuity: short-term spatial locality and long-term trajectory coherence.
HLC$^2$ first models event dependencies within multi-scale spatiotemporal grids, thereby exploiting the short-term spatial locality of tiny objects to extract local motion cues. It then propagates historical motion context across consecutive windows and injects it into local event features, leveraging long-term trajectory coherence to consolidate weak local motion cues for robust segmentation.
Experiments on EV-UAV, EV-Flying, and FRED-Seg demonstrate that HLC$^2$ achieves IoU scores of 90.45\%, 70.00\%, and 63.51\%, respectively, outperforming state-of-the-art approaches.
Further analyses show that HLC$^2$ provides a controllable trade-off between stream-level processing time and online response latency. We will release the source code.
\end{abstract}


\section{Introduction}
\label{sec:introduction}

\begin{figure}[t!]
\centering
\includegraphics[width=1.0\linewidth]{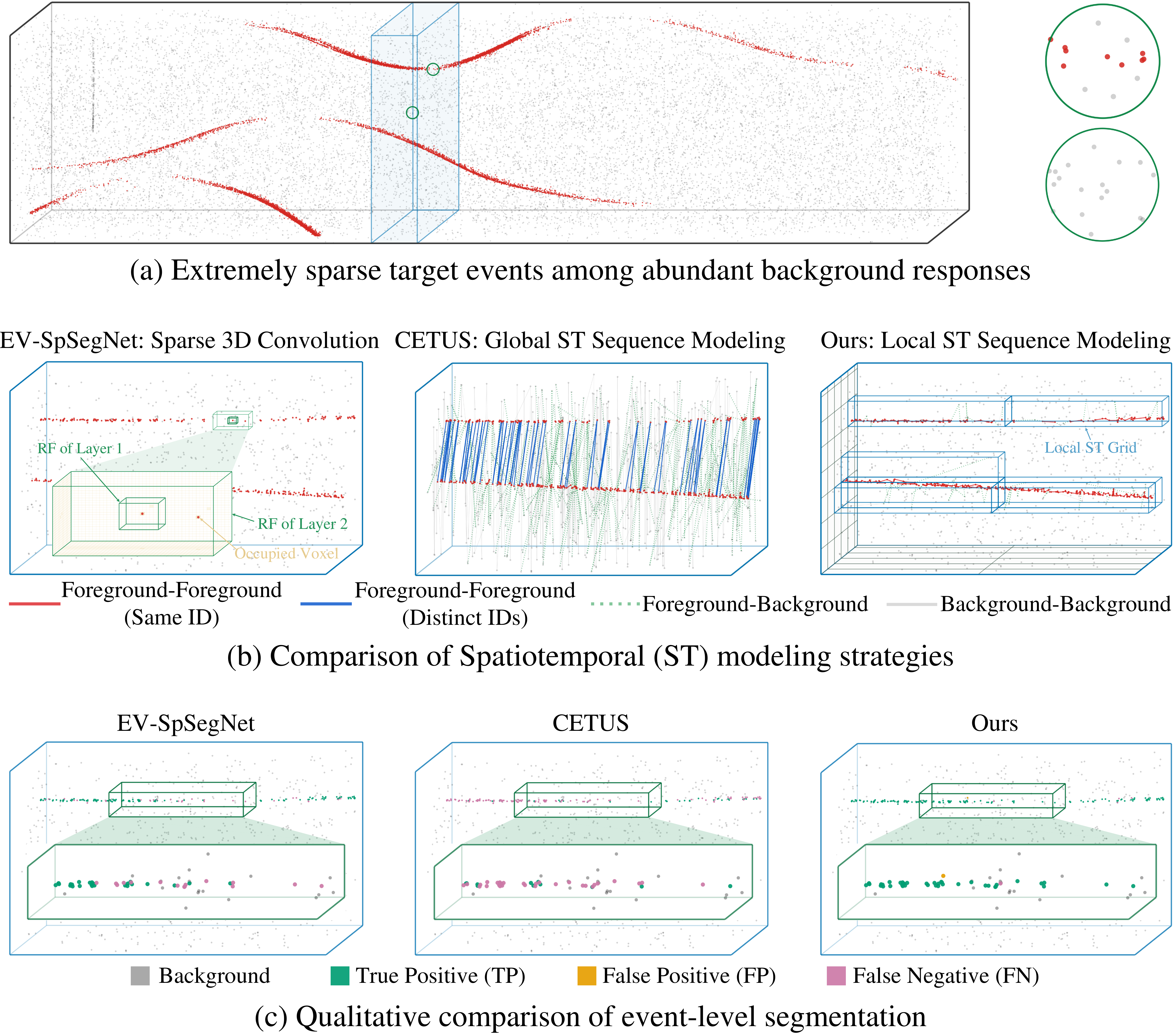}
\vspace{-4mm}
\caption{Illustration of our motivation and key insight. (a) Tiny object events form sparse trajectories in the event stream, while target and background events within a very small region can appear similar. (b) Representative spatiotemporal (ST) modeling strategies organize event dependencies differently; red, blue, green, and gray lines indicate same-ID foreground-foreground, different-ID foreground-foreground, foreground-background, and background-background links, respectively; RF denotes the receptive field. EV-SpSegNet models long voxelized event clips with a U-shaped sparse 3D convolutional network; however, repeated downsampling tends to blur fine-grained event structures and mix target events with nearby background responses. CETUS constructs a global temporal sequence that may link foreground events across object identities or to spatially distant background events, while our method restricts sequence modeling to local ST grids. (c) Qualitative results show that HLC$^2$ produces fewer FPs and FNs on this extremely sparse event segment.}
\label{Fig:introduction}
\end{figure}

Event cameras asynchronously record brightness changes with microsecond temporal resolution and high dynamic range~\cite{Gallego2022EventVisionSurvey,Perot2020MegapixelEventDetection,Gehrig2023RVT}. These properties make event streams well suited to flying tiny object perception in applications such as anti-UAV surveillance and bird monitoring.
Existing event-based detectors usually localize objects by predicting bounding boxes at selected timestamps~\cite{Peng2024SAST,Wang2025MoEHCO,Lu2025FlexEvent}, which provide only a coarse representation of flying tiny object trajectories.
Recently, event-level tiny object segmentation has attracted increasing attention as a fine-grained formulation of event-based tiny object perception~\cite{Chen2025EVUAV,CETUS}.
It labels individual events as foreground or background, thereby representing flying tiny object trajectories at the event level.

For event-level segmentation of flying tiny objects, the fundamental challenge lies in the extreme imbalance between sparse target events and abundant background or noise responses. In EV-UAV~\cite{Chen2025EVUAV}, foreground events account for only 3.21\% of all events. Fig.~\ref{Fig:introduction}(a) shows a representative EV-UAV example, where sparse target events are embedded in background responses. The zoomed-in view shows that foreground and background events can appear similar when an individual event is considered together with only a few spatiotemporal neighbors. This suggests that the evidence provided by an individual event and a few of its neighbors is insufficient for reliable foreground-background discrimination.
In contrast, over a broader spatiotemporal scale, target events form structured patterns induced by continuous target motion. Specifically, continuous target motion gives rise to short-term spatial locality and long-term trajectory coherence: target events remain spatially localized over short intervals and evolve consistently along their trajectories over long time spans. Together, these properties provide reliable cues for identifying target events. This suggests that reliable event-level segmentation requires modeling spatiotemporal dependencies within an appropriately broad context, allowing each event to be interpreted in relation to continuous target motion.

Existing methods model spatiotemporal dependencies differently, as summarized in Fig.~\ref{Fig:introduction}(b). EV-SpSegNet~\cite{Chen2025EVUAV}, a pioneering method, represents a long event clip as a voxelized point cloud and models broad spatiotemporal dependencies with a U-shaped sparse 3D convolutional network. While effective at leveraging long-range contexts, this design does not explicitly leverage the above-mentioned motion properties of flying tiny objects.
Moreover, repeated downsampling tends to blur fine-grained event structures and mix sparse target events with nearby background responses.
CETUS~\cite{CETUS} takes a different route by organizing raw events into a global time-ordered sequence and applying Mamba~\cite{Mamba} to model event-level long-range spatiotemporal dependencies. This global serialization supports causal processing but overlooks the motion continuity of flying tiny objects. As illustrated by the blue and green links in Fig.~\ref{Fig:introduction}(b), CETUS inevitably connects target events to many spatially distant events from other object identities or to background responses. Such connections interfere with local motion cue extraction. Overall, these methods do not explicitly incorporate the motion properties into spatiotemporal dependency modeling.

To address this issue, we propose History-guided Local Cue Consolidation (HLC$^2$) for event-level tiny object segmentation. HLC$^2$ processes the event stream in a window-by-window manner. It first extracts local motion cues from the current window and then consolidates them with historical motion context propagated across preceding windows. Hence, event-level discrimination is supported by both short-term local motion cues and long-term historical motion context.
Specifically, for each window, HLC$^2$ performs event-level sequence modeling within multi-scale grids to capture local motion cues. Fig.~\ref{Fig:introduction}(b) illustrates the sequence modeling within a fine-grained grid. This design avoids interference from spatially distant distractor events, exploiting the short-term spatial locality of tiny objects. HLC$^2$ further consolidates the captured local motion cues through a context propagation and injection mechanism. Technically, historical motion context is propagated across windows through temporal updating and spatial diffusion. The resulting context is then injected into event-level features of the current window. This mechanism enables HLC$^2$ to interpret ambiguous local cues using historical motion context accumulated along target trajectories. Finally, the consolidated event-level features are used to predict foreground probabilities.

We further introduce a lightweight trajectory aggregation strategy that groups foreground events into object-specific trajectories, enabling event-level instance segmentation based on the foreground-background segmentation results. We conduct extensive experiments on EV-UAV~\cite{Chen2025EVUAV}, EV-Flying~\cite{Magrini2025EVFlying}, and FRED-Seg~\cite{Magrini2025FRED}. The results demonstrate that HLC$^2$ outperforms existing methods in foreground-background segmentation and also achieves promising performance in instance segmentation. Fig.~\ref{Fig:introduction}(c) qualitatively shows that our method more accurately identifies sparse foreground events while suppressing background responses, leading to fewer false negatives and false positives than EV-SpSegNet and CETUS.
Our contributions can be summarized as follows:
\begin{itemize}
    \item We propose the HLC$^2$ framework, which consolidates local motion cues with propagated historical motion context for robust event-level tiny object segmentation under extreme foreground sparsity.
    \item We design a local motion cue extraction scheme that exploits short-term spatial locality to reduce interference from distant distractors. We also propose a context propagation and injection mechanism that leverages long-term trajectory coherence to consolidate weak local cues.
    \item We conduct extensive experiments on diverse benchmarks, and the results demonstrate the effectiveness and efficiency of HLC$^2$.
\end{itemize}

\begin{figure*}[t]
    \centering
    \includegraphics[width=\textwidth]{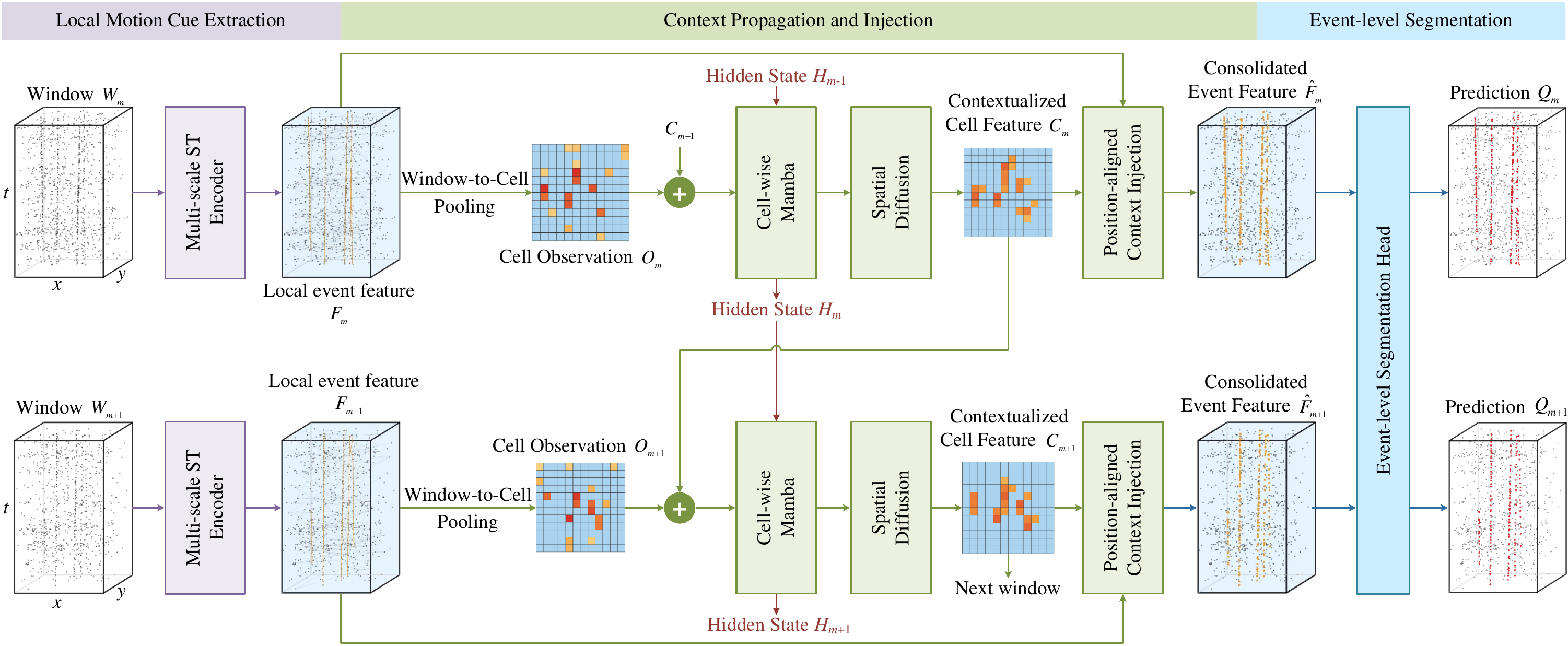}
    \caption{Overview of the proposed HLC$^2$ framework for event-level tiny object segmentation. Given an event window $W_m$, the multi-scale ST encoder extracts local motion cues, yielding local event features $F_m$. To propagate these cues across windows, window-to-cell pooling aggregates $F_m$ into the cell observation $O_m$. It is then integrated with historical motion context through cell-wise temporal updating and spatial diffusion to produce the contextualized cell feature $C_m$. The resulting $C_m$ serves both the current and next windows: it is injected back into ${F}_m$ to produce the consolidated event features $\hat{F}_m$, and it is also propagated to $W_{m+1}$ for subsequent prediction. Finally, the event-level segmentation head maps $\hat{F}_m$ to foreground probabilities $Q_m$.}
    \label{fig:overall_framework}
\end{figure*}

\section{Related Work}
\label{sec:related_work}

\subsection{Event-Based Tiny Object Detection and Segmentation}

Event-based object perception has attracted increasing attention, as event streams provide high temporal resolution and robustness to high-speed motion, high dynamic range, and low-light conditions~\cite{Gallego2022EventVisionSurvey,LineBasedPose2024,DarkEvGS2026}.
Most existing event-based object perception studies~\cite{Tournemire2020LargeScaleEventDetection,Yen2024TrackingAssisted,DroneDetection2025} focus on localizing objects by predicting bounding boxes at selected timestamps.
Recently, EV-UAV~\cite{Chen2025EVUAV} introduced event-level tiny object segmentation as a finer-grained alternative to bounding box detection, with each event in anti-UAV scenes assigned a foreground or background label.
To support this setting, EV-UAV~\cite{Chen2025EVUAV} provides event-level anti-UAV annotations and EV-SpSegNet, a strong baseline for event-level tiny object segmentation. Its U-shaped sparse 3D convolutional design effectively captures long-range spatiotemporal dependencies, but does not explicitly leverage the motion properties of flying tiny objects.

CETUS~\cite{CETUS} further studies low-latency event-level tiny object segmentation through causal raw event processing with Mamba~\cite{Mamba}. This design reduces the waiting time associated with fixed-duration windows, but its global temporal serialization tends to mix valuable target responses with many spatially distant distractors or background events.
ESOD~\cite{Liang2025ESOD} studies event-based small object detection and proposes FDDNet with deformable temporal receptive fields under bounding-box supervision.
Broader event detection studies have advanced event representations and efficient object-level perception~\cite{Perot2020MegapixelEventDetection,Gehrig2023RVT,Peng2023GET,Peng2024SAST}.
Motion-oriented event perception methods~\cite{Fu2023DANet,Chen2025CrossEI,SpikeBasedMotionEstimation2023,ISTASTrack2026} also demonstrate the value of event motion cues, although they typically predict bounding boxes or tracks rather than event-level labels. These studies highlight the importance of motion cues, but event-level tiny object segmentation poses a more challenging requirement: exploiting short-term spatial locality and long-term trajectory coherence to distinguish sparse target events from background responses. HLC$^2$ is developed for this purpose by consolidating local motion cues with time-evolving historical motion context.

\subsection{Event Representations for Object Perception}

Event representations are central to event-based object perception because raw events are asynchronous, sparse, and irregular~\cite{MotionAppearanceDecoupling2025,SpikingTransferLearning2024}.
Common strategies~\cite{Perot2020MegapixelEventDetection,Gehrig2023RVT,Peng2023GET,Peng2024SAST} convert events into frames, voxel grids, sparse tensors, or tokens, aggregating asynchronous events into compact representations that can be processed by convolutional, recurrent, or attention-based backbones. Specifically,
RED~\cite{Perot2020MegapixelEventDetection}, RVT~\cite{Gehrig2023RVT}, and SAST~\cite{Peng2024SAST} establish strong detection paradigms through recurrent modeling, local/dilated attention, and sparse token selection.
Event-stream representation learning methods, such as EvRepSL~\cite{Qu2024EvRepSL}, further emphasize informative event statistics.
Beyond conventional event frames and voxels, recent methods refine how events are organized for detection.
GET~\cite{Peng2023GET} groups events into temporal-polarity tokens, FlexEvent~\cite{Lu2025FlexEvent} studies event-frame detection across different operating frequencies, and MoE-HCO~\cite{Wang2025MoEHCO} develops an event detection framework inspired by heat conduction.
These designs improve event-based detection from complementary perspectives, but their representations and heads remain mainly optimized for object-level box prediction.
For tiny objects, overly compact aggregation can blur fine-grained temporal evidence carried by only a few foreground events.
In contrast, HLC$^2$ keeps event-level features as the primary representation, preserving sparse foreground evidence while enhancing it with local spatiotemporal cues and cross-window historical context.

\subsection{Event-Based Semantic Segmentation}

Event-level tiny object segmentation aims to identify sparse target events from asynchronous event streams.
Event-based semantic segmentation~\cite{Alonso2019EVSegNet,Jing2024HPLESS} is related to this setting, but usually uses event streams to predict semantic labels for image-plane pixels or regions.
Existing studies have advanced event-based semantic segmentation from complementary perspectives, including event-prior attention~\cite{Jia2023PosteriorAttention}, semantic knowledge transfer and open-vocabulary learning~\cite{Sun2022ESS,OpenESS2024,Rahman2024OVOSE}, and semantic-edge or density-aware feature fusion~\cite{Zhao2025ESEG}.
These methods demonstrate the value of event-specific priors for segmentation, but their outputs are typically image-plane semantic maps rather than asynchronous event-level foreground labels.
This differs from our setting, where the model must identify a small number of foreground events from cluttered background and noise responses.

\subsection{Mamba-based Models for Event Streams}

Recent event-based methods~\cite{Yang2025SMamba,CETUS,Wang2026MambaEVT} increasingly adopt Mamba-style state space models~\cite{Mamba} for efficient sequence modeling.
SMamba~\cite{Yang2025SMamba} introduces Sparse Mamba for event-based object detection, while CETUS~\cite{CETUS} uses Mamba for causal temporal modeling of event streams.
MambaEVT~\cite{Wang2026MambaEVT}, Mamba-FETrack~\cite{Huang2024MambaFETrack}, and MamTrack~\cite{Sun2025MamTrack} further explore state space models for event-based or RGB-event tracking, where the outputs are boxes or trajectories rather than event-level masks.
These works emphasize long-sequence efficiency, sparse token modeling, or tracking memory.
HLC$^2$ employs Mamba in two task-specific components: in-grid local Mamba models dependencies within local spatiotemporal grids, whereas the Cell-wise Mamba updates temporal states at spatially aligned cells across windows.

\section{Method}
\label{sec:method}

In this section, we first define the event-level tiny object segmentation problem. Then we present the History-Guided Local Cue Consolidation (HLC$^2$) framework, which is designed to explicitly exploit the two properties of flying tiny objects: short-term spatial locality and long-term trajectory coherence.

\subsection{Problem Formulation}
\label{subsec:problem_formulation}

Let $\mathcal{E}=\{e_i\}_{i=1}^{N}$ denote an asynchronous event stream with $N$ events, where each event $e_i=(x_i,y_i,t_i,p_i)$ represents a brightness change of polarity $p_i$ at pixel location $(x_i,y_i)$ and timestamp $t_i$. For event-level tiny object segmentation, each event is associated with a binary label $\ell_i\in\{0,1\}$, where $\ell_i=1$ indicates that the event belongs to a tiny object and $\ell_i=0$ denotes a background or noise event. Given $\mathcal{E}$, the goal is to predict an event-level foreground probability $q_i\in[0,1]$ for every event, producing event-level tiny object segmentation of the event stream.

Unlike bounding box detection on event streams, which predicts object locations at selected timestamps, event-level segmentation aims to classify the sparse events that form tiny object trajectories. This setting is particularly challenging because foreground events occupy only a very small fraction of the event stream and can be difficult to distinguish locally from background responses.

\subsection{Framework Overview}
\label{subsec:framework_overview}

Fig.~\ref{fig:overall_framework} presents the overall framework of HLC$^2$.
It processes the event stream in a window-by-window manner.
Within each input window, HLC$^2$ first extracts local motion cues from the current event segment and then consolidates them through context propagation and injection to support robust event-level foreground prediction.
Since the prediction for each window uses only the current window and the context accumulated from historical windows, HLC$^2$ can be regarded as a window-level causal method, similar to existing approaches~\cite{Gehrig2023RVT,Peng2024SAST}.

Specifically, for the current window $W_m$, HLC$^2$ first employs a multi-scale spatiotemporal (ST) encoder to capture local motion cues and produce event-level features $F_m$.
The resulting event-level features are then converted into a cell observation map $O_m$ through Window-to-Cell Pooling. In this operation, the image plane is partitioned into regular spatial cells, each of which aggregates events over the full temporal span of $W_m$. Events are assigned to cells according to their spatial coordinates, and event features within the same cell are aggregated by score-weighted averaging, yielding one observation token per cell. Herein, $O_m$ summarizes the current-window motion evidence on a regular cell map.

After Window-to-Cell Pooling, HLC$^2$ propagates historical motion context in both temporal and spatial dimensions based on the cell observation map $O_m$.
The temporal update is performed independently at each spatially aligned cell, with the recurrent hidden state $H_m$ carrying cell-wise temporal information across consecutive windows. The temporally updated cell feature is further diffused over local spatial neighborhoods to account for target motion between neighboring cells, producing the contextualized cell feature $C_m$. The resulting $C_m$ is injected back into position-aligned event-level features to produce the consolidated event feature $\hat{F}_m$ for current-window prediction, and is also propagated to the next window.
Finally, the event-level segmentation head predicts the foreground probabilities $Q_m=\{q_{m,i}\}_{i=1}^{N_m}$ for all events in $W_m$. We detail the core components of HLC$^2$ below.

\subsection{Local Motion Cue Extraction}
\label{subsec:motion_constrained_local_cue_extraction}

\begin{figure}[t]
    \centering
    \includegraphics[width=1.0\linewidth]{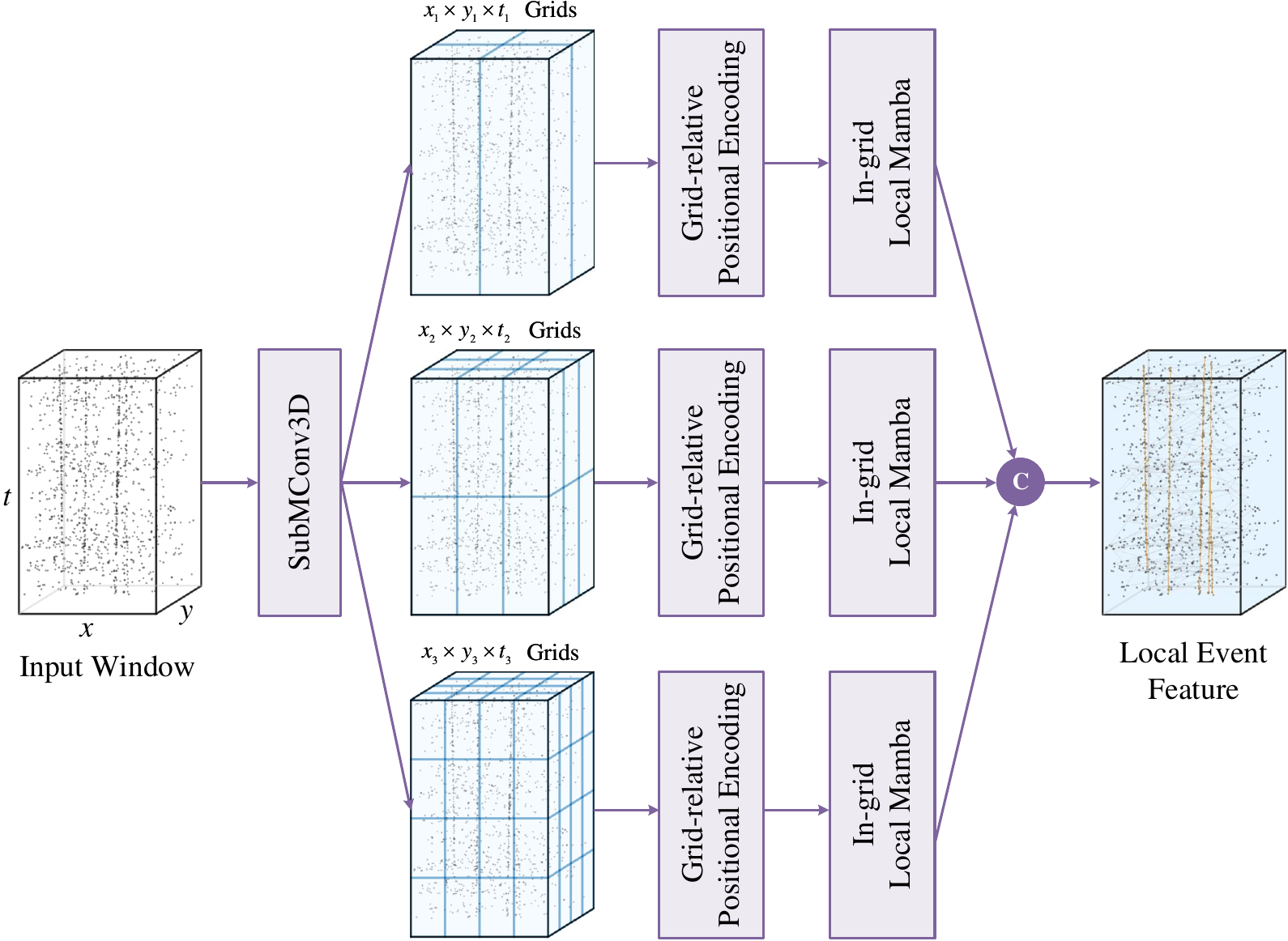}
    \caption{Illustration of the multi-scale spatiotemporal (ST) encoder. Given an event window, a lightweight sparse 3D convolution (SubMConv3D) first produces the initial event features, which are then partitioned into multiple local ST grids with different spatial and temporal strides. Within each grid, In-grid Local Mamba models local dependencies among event features with grid-relative positional encoding. The outputs from all scales are concatenated to form the local event features.}
    \label{fig:multi_grid_local_st_encoder}
\end{figure}

In light of the short-term spatial locality of flying tiny objects, we design a multi-scale ST encoder to extract local motion cues from the event window.
This encoder constrains event dependency modeling within local ST grids at multiple scales, allowing motion cues induced by different object velocities to be captured locally.
As illustrated in Fig.~\ref{fig:multi_grid_local_st_encoder}, this encoder consists of three main operations: multi-scale ST grid partitioning, grid-relative positional encoding, and in-grid sequence modeling with local Mamba.

Given the event window $W_m=\{e_{m,i}\}_{i=1}^{N_m}$, let $\bm{p}_{m,i}=(x_{m,i},y_{m,i},t_{m,i})$ denote the spatiotemporal coordinate of event $e_{m,i}$.
We first apply a lightweight sparse 3D convolution (SubMConv3D)~\cite{graham20183d} to extract the initial event features $X_m$, allowing each event to aggregate responses from events within its immediate spatiotemporal neighborhood. To capture local motion cues at different granularities, $W_m$
is partitioned into local ST grids using $S$ stride vectors $\{\Delta^{(s)}\}_{s=1}^{S}$, where $\Delta^{(s)}=(\Delta_x^{(s)},\Delta_y^{(s)},\Delta_t^{(s)})$.
At each scale, every event is assigned to one grid, resulting in scale-specific grid memberships.
The grid assignment and grid-relative coordinate of event $e_{m,i}$ at scale $s$ can be formulated as follows:
\begin{equation}
\bm{b}_{m,i}^{(s)}
=
\left\lfloor
\frac{\bm{p}_{m,i}}{\Delta^{(s)}}
\right\rfloor,\quad
\bm{r}_{m,i}^{(s)}
=
\frac{
\bm{p}_{m,i}-\bm{b}_{m,i}^{(s)}\odot\Delta^{(s)}
}{
\Delta^{(s)}
},
\label{eq:local_grid_assignment}
\end{equation}
where \(\bm{b}_{m,i}^{(s)}\) specifies the local ST grid to which the event $e_{m,i}$ belongs, and \(\bm{r}_{m,i}^{(s)}\) records its relative position inside that grid. 

Within each grid, events are organized as a time-ordered sequence. We introduce a grid-relative positional encoding operation $\rho_s(\bm{r}_{m,i}^{(s)})$ to preserve fine-grained spatiotemporal structure inside the grid, and then apply an in-grid local Mamba block to model event-level dependencies only among events assigned to the same grid:
\begin{equation}
U_m^{(s)}
=
\Phi_{\mathrm{LM}}^{(s)}
\left(
X_m+\rho_s(R_m^{(s)}),
B_m^{(s)}
\right).
\label{eq:local_mamba}
\end{equation}
Here, $B_m^{(s)}=\{\bm{b}_{m,i}^{(s)}\}_{i=1}^{N_m}$ denotes the grid assignments, $R_m^{(s)}=\{\bm{r}_{m,i}^{(s)}\}_{i=1}^{N_m}$ denotes the corresponding relative coordinates, $\rho_s(\cdot)$ is a scale-specific MLP that encodes the grid-relative coordinate into the event feature space, $\Phi_{\mathrm{LM}}^{(s)}$ denotes the in-grid local Mamba block at scale $s$, and $U_m^{(s)}$ is the resulting event-level feature at that scale. Herein, the local Mamba block is applied independently within each grid.

The outputs from all grid scales are then fused to form the local event feature of the current window:
\begin{equation}
F_m
=
\phi_{\mathrm{concat}}
\left(
U_m^{(1)}, U_m^{(2)}, \ldots, U_m^{(S)}
\right).
\label{eq:multi_scale_fusion}
\end{equation}
Here, $\phi_{\mathrm{concat}}$ denotes channel-wise concatenation over all grid scales.
By restricting sequence modeling to local ST grids while using multiple grid scales, the encoder captures short-term motion patterns without directly coupling events from spatially distant background regions or other objects.
The resulting $F_m$ provides an event-level representation of the local motion cues captured in $W_m$.

\subsection{Context Propagation and Injection}
\label{subsec:spatiotemporal_context_propagation_injection}

To further consolidate the captured local motion cues with the historical motion context, we design a context propagation and injection mechanism, enabling HLC$^2$ to explicitly exploit the long-term trajectory coherence of flying tiny objects.
Since irregular asynchronous events lack stable spatial correspondences across windows, directly propagating historical context at the event level is inefficient. We therefore convert the event features in each window into a regular cell observation map, enabling context propagation across spatially aligned cells. After cell-level propagation, the contextualized cell features are then injected back into the corresponding event-level features, producing consolidated event features for segmentation. Specifically, we implement this mechanism through three stages: window-to-cell pooling, spatiotemporal context propagation, and position-aligned context injection. Next, we describe each stage in detail.

\vspace{1.5mm}
\subsubsection{Window-to-Cell Pooling}
\label{subsubsec:window_to_cell_pooling}
Let $\mathcal{C}$ denote the set of regular spatial cells on the image plane. These spatial cells are distinct from the local ST grids introduced in Sec.~\ref{subsec:motion_constrained_local_cue_extraction}.
We denote the cell observation map of window $W_m$ as $O_m$, where $O_m(c)$ summarizes the local motion observation of events falling into cell $c$ over the temporal span of $W_m$.
For each spatial cell $c\in\mathcal{C}$, the assigned event indices are defined as follows:
\begin{equation}
\mathcal{I}_m(c)=\left\{i\,\middle|\,(x_{m,i},y_{m,i})\in c,\ e_{m,i}\in W_m\right\}.
\label{eq:cell_event_set}
\end{equation}
As events assigned to the same cell may contain both foreground responses and background noise, we use a learnable score to weight their contributions during pooling. Technically, the pooling weight $\omega_{m,i}$ for event feature $F_{m,i}$ is computed by a linear layer followed by a sigmoid function. The cell observation is then obtained by normalized weighted averaging:
\begin{equation}
O_m(c)=
\frac{
\sum_{i\in\mathcal{I}_m(c)} \omega_{m,i}F_{m,i}
}{
\sum_{i\in\mathcal{I}_m(c)} \omega_{m,i}
}.
\label{eq:window_to_cell_pooling}
\end{equation}
Thus, \(O_m(c)\) represents the local motion observation at cell \(c\) in the current window, and the map \(O_m\) provides a regular cell-level representation for subsequent context propagation.

\vspace{1.5mm}
\subsubsection{Spatiotemporal Context Propagation}
\label{subsubsec:spatiotemporal_context_propagation}

\begin{figure}[t]
    \centering
    \includegraphics[width=\linewidth]{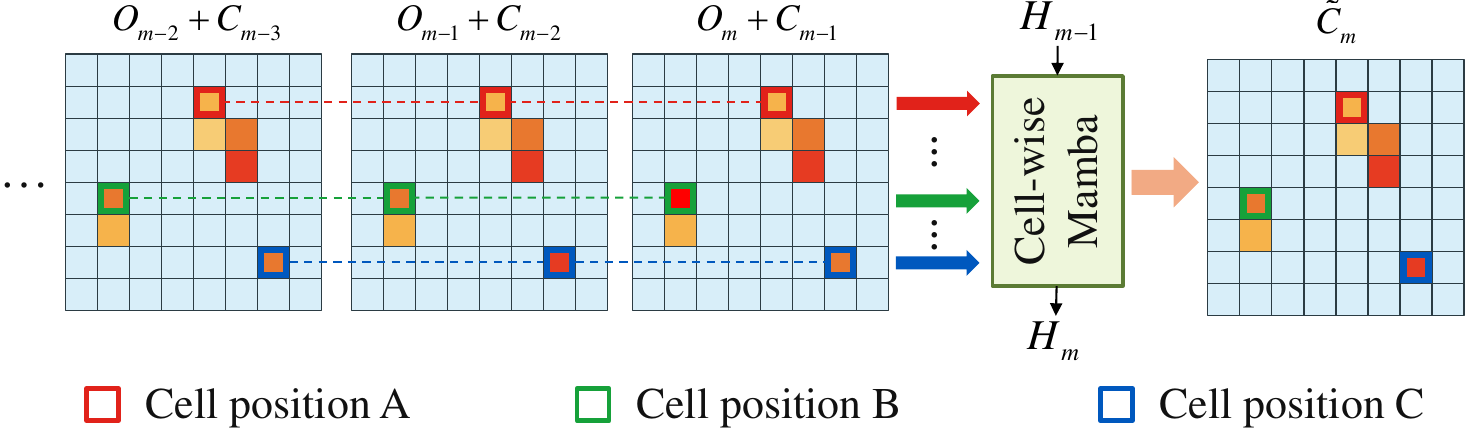}
    \caption{Illustration of Cell-wise Mamba for temporal context propagation. For each spatial cell, the fused inputs $O_\tau + C_{\tau-1}$ form a temporal sequence along the window dimension. At $W_m$, Cell-wise Mamba processes the current fused input $O_m+C_{m-1}$ together with the inherited hidden state $H_{m-1}$, producing the temporally updated cell feature $\tilde{C}_m$ and hidden state $H_m$.}
    \label{fig:cell_wise_mamba}
\end{figure}

With the regular cell observation maps across consecutive windows, we propagate the historical context along temporal and spatial dimensions to characterize target motion and leverage it for prediction.
The cell-wise temporal update captures context continuity at spatially aligned cell locations across consecutive windows, while spatial diffusion transfers the updated context to nearby cells to accommodate target displacement.

Specifically, we implement temporal propagation using a Cell-wise Mamba block, as shown in Fig.~\ref{fig:cell_wise_mamba}. For each spatial cell $c$, the block recurrently processes a sequence of fused cell inputs across consecutive windows, where the input at $W_\tau$ combines the current observation $O_\tau(c)$ with the contextualized cell feature $C_{\tau-1}(c)$ propagated from the previous window. At the current window $W_m$, Cell-wise Mamba processes this fused input with the hidden state $H_{m-1}(c)$, producing the temporally updated cell feature $\tilde{C}_m(c)$ and the updated hidden state $H_m(c)$. This cell-wise recurrence captures the temporal continuity of target responses at spatially aligned cell locations. To accommodate target displacement between neighboring cells, we further apply spatial diffusion to the temporally updated features within $\mathcal{N}(c)$, producing the contextualized cell feature $C_m(c)$. Herein, $\mathcal{N}(c)$ denotes the neighborhood of cell $c$.
The resulting $C_m(c)$ is injected into the current-window event features and passed to the next window as propagated context. The overall propagation process is formulated as follows:

\begin{equation}
\begin{aligned}
& \tilde{C}_m(c), H_m(c) = \Phi_{\mathrm{CM}}\left(O_m(c)+C_{m-1}(c), H_{m-1}(c)\right),\\
& C_m(c) = \phi_{\mathrm{diff}}
\left(\{\tilde{C}_m(c')\,|\,c'\in\mathcal{N}(c)\}\right)
\end{aligned}
\label{eq:spatiotemporal_context_propagation}
\end{equation}
where $\Phi_{\mathrm{CM}}$ denotes Cell-wise Mamba, $H_m(c)$ is the recurrent hidden state at cell $c$, and $\phi_{\mathrm{diff}}$ denotes spatial diffusion. We implement it using a lightweight block consisting of a depthwise spatial convolution followed by a pointwise convolution. This block effectively spreads features across neighboring cells with limited computational overhead.

\subsubsection{Position-Aligned Context Injection}
\label{subsubsec:position_aligned_context_injection}

After spatiotemporal context propagation, we inject $C_m$ back into the corresponding local event features $F_m$ to consolidate the local motion cues, producing the consolidated event features for final segmentation. Specifically, for each event $e_{m,i}$, let $c_{m,i}$ denote the spatial cell to which it belongs.
The contextualized cell feature $C_m(c_{m,i})$ is gathered from the corresponding cell and fused with the event-level feature by a residual connection:
\begin{equation}
\hat{F}_{m,i}
=
F_{m,i}
+\alpha C_m(c_{m,i}),
\label{eq:position_aligned_injection}
\end{equation}
where $\alpha$ is a learnable injection strength factor. This position-aligned injection preserves event-level prediction granularity while allowing each event to access historical motion context updated across windows and diffused over neighboring cells. In this way, ambiguous local event cues in the current window can be interpreted with historical trajectory information.

\subsection{Event-Level Segmentation and Optimization}
\label{subsec:event_level_segmentation_optimization}

The consolidated event feature $\hat F_m$ is fed into an event-level segmentation head to predict the foreground probabilities $Q_m$.
The segmentation head employs a lightweight architecture consisting of a channel attention block, an MLP block, and a sigmoid activation.
During training, we follow the same window-by-window processing scheme as during inference: consecutive windows are processed in temporal order, with the recurrent states retained in the computation graph across windows. Pointwise binary cross-entropy is computed between the predicted probabilities and binary labels for all processed events, and the resulting loss is backpropagated through the entire window sequence. This optimization scheme enables HLC$^2$ to learn cross-window temporal dependencies.

\section{Experiments}

\subsection{Benchmarks and Metrics}
\label{subsec:benchmarks_metrics}

We evaluate HLC$^2$ on EV-UAV, EV-Flying, and FRED-Seg, which provide diverse settings for event-level tiny object segmentation.
All datasets are organized as asynchronous event streams, and each event is treated as a point in the $x$-$y$-$t$ space for event-level foreground-background segmentation.
EV-UAV~\cite{Chen2025EVUAV} is the only benchmark among the three that provides native event-wise labels and is therefore used as the primary benchmark.
To broaden the evaluation, we further adapt EV-Flying~\cite{Magrini2025EVFlying} and FRED~\cite{Magrini2025FRED}, which were originally annotated with bounding boxes, into event-level segmentation benchmarks with box-derived labels.
Following the EV-UAV annotation strategy, each 2D box in EV-Flying and FRED is extended over its corresponding temporal interval to form an $x$-$y$-$t$ spatiotemporal volume, and events inside the volume are labeled as foreground.
For consistency with EV-UAV~\cite{Chen2025EVUAV}, all event streams in EV-Flying~\cite{Magrini2025EVFlying} and FRED~\cite{Magrini2025FRED} are divided into clips of 8000 ms.

\vspace{1.5mm}
\noindent\textbf{EV-UAV.}
EV-UAV~\cite{Chen2025EVUAV} is an event-based tiny object benchmark for anti-UAV scenarios, collected with a DAVIS346 sensor at a spatial resolution of $346\times260$.
It contains 147 event clips, each lasting 8 s, split into 99 training, 24 validation, and 24 test clips.
EV-UAV is characterized by extremely sparse target events and tiny object scales, with foreground target events accounting for only 3.21\% of all events and an average object size of $6.8\times5.4$ pixels.

\vspace{1.5mm}
\noindent\textbf{EV-Flying.}
EV-Flying~\cite{Magrini2025EVFlying} is a dataset of flying objects in natural outdoor scenes, covering birds, insects, and UAVs, captured at a resolution of $1280\times720$.
The original event streams in EV-Flying contain substantial hot pixel noise, with many background events repeatedly appearing at fixed pixel locations over long periods. We filter the hot pixels and convert the box annotations into event-level labels. The processed streams are divided into 512 clips: 218 for training, 177 for validation, and 117 for testing.
Target events account for 8.12\% of all events, and the average object size is $32.8\times31.2$ pixels.
Despite hot pixel filtering, residual background noise remains visible in many samples, as shown in Fig.~\ref{fig:qualitative_main}.

\vspace{1.5mm}
\noindent\textbf{FRED-Seg.}
FRED~\cite{Magrini2025FRED} is a large-scale RGB-event dataset, with an event camera resolution of $1280\times720$.
It contains more than 7 hours of annotated UAV trajectories.
We construct FRED-Seg from the official test set of FRED to evaluate event-level segmentation.
Each bounding box is extended to the preceding 33.333 ms interval, and events inside the resulting spatiotemporal volume are labeled as foreground. FRED-Seg contains 529 clips of 8000 ms, with a target-event ratio of 16.87\% and an average object size of $54.4\times34.5$ pixels.
In this benchmark, models trained on EV-Flying are directly evaluated on FRED-Seg. This cross-dataset evaluation measures the generalization ability of each approach.

\vspace{1mm}
\noindent\textbf{Metrics.}
Following EV-UAV~\cite{Chen2025EVUAV}, we report intersection-over-union (IoU), segmentation accuracy (ACC), detection probability ($P_d$), and false alarm rate ($F_a$) for event-level foreground-background segmentation.
We use IoU as the primary metric because it directly measures foreground-event overlap under sparse target-event distributions. We adopt the metric calculation methodology of CETUS~\cite{CETUS}.

\begin{table*}[t!]
\centering
\setlength{\tabcolsep}{14pt}
\renewcommand{\arraystretch}{1.1}
\caption{Comparison with state-of-the-art methods on the EV-UAV dataset. Baseline results are taken from CETUS~\cite{CETUS}.}
\vspace{-2mm}
\label{tab:sota_evuav}
\resizebox{0.9\linewidth}{!}{
\begin{tabular}{lcccccc}
\toprule
Methods & Publication & Event Representation & IoU(\%)$\uparrow$ & ACC(\%)$\uparrow$ & $P_d$(\%)$\uparrow$ & $F_a(10^{-4})\downarrow$ \\
\midrule
SSD~\cite{Liu2016SSD} & ECCV 2016 & Event Count & 33.31 & 37.41 & 27.40 & 3616.23 \\
\rowcolor{TableCyan}
Faster R-CNN~\cite{Ren2017FasterRCNN} & TPAMI 2017 & Event Count & 48.61 & 38.88 & 28.53 & 5093.73 \\  
DETR~\cite{Carion2020DETR} & ECCV 2020 & Event Count & 39.95 & 44.06 & 32.96 & 4663.07 \\  
\rowcolor{TableCyan}
YOLOv10-S~\cite{Wang2024YOLOv10} & NeurIPS 2024 & Event Count & 42.84 & 43.74 & 33.52 & 4355.09 \\  
\midrule
EMS-YOLO~\cite{Su2023EMSYOLO} & ICCV 2023 & Event Frames & 48.40 & 56.23 & 52.79 & 829.85 \\  
\rowcolor{TableCyan}
Spike-YOLO~\cite{Luo2024SpikeYOLO} & ECCV 2024 & Event Frames & 57.84 & 63.22 & 62.10 & 409.02 \\  
GET~\cite{Peng2023GET} & ICCV 2023 & Group Tokens & 53.06 & 64.07 & 63.25 & 342.32 \\  
\rowcolor{TableCyan}
RED~\cite{Perot2020MegapixelEventDetection} & NeurIPS 2020 & Voxel Grids & 47.37 & 59.66 & 55.99 & 755.33 \\  
RVT~\cite{Gehrig2023RVT} & CVPR 2023 & Voxel Grids & 56.87 & 67.31 & 62.86 & 411.23 \\
\rowcolor{TableCyan}
SAST~\cite{Peng2024SAST} & CVPR 2024 & Voxel Grids & 45.16 & 52.69 & 53.34 & 1110.21 \\
\midrule
KPConv~\cite{Thomas2019KPConv} & ICCV 2019 & Points & 63.43 & 75.04 & 71.44 & 120.53 \\
\rowcolor{TableCyan}
RandLA-Net~\cite{Hu2020RandLANet} & CVPR 2020 & Points & 66.23 & 77.67 & 73.49 & 51.33 \\
COSeg~\cite{An2024COSeg} & CVPR 2024 & Points & 68.30 & 79.82 & 74.28 & 68.02 \\
\rowcolor{TableCyan}
EV-SpSegNet~\cite{Chen2025EVUAV} & ICCV 2025 & Points & 72.59 & 85.18 & 80.75 & \underline{12.04} \\ 
CETUS~\cite{CETUS} & arXiv 2025 & Event Streams & \underline{86.40} & \underline{92.29} & \underline{91.82} & \textbf{6.44} \\ 
\rowcolor{TableCyan}
\textbf{HLC$^2$} (Ours) & -- & Points & \textbf{90.45} & \textbf{94.47} & \textbf{95.18} & 45.43 \\ 
\bottomrule
\end{tabular}}
\vspace{0.5mm}
\end{table*}

\begin{table*}[t!]
\centering
\setlength{\tabcolsep}{14pt}
\renewcommand{\arraystretch}{1.1}
\caption{Comparison with state-of-the-art methods on the EV-Flying dataset.}
\vspace{-2mm}
\label{tab:sota_ev_flying}
\resizebox{0.9\linewidth}{!}{
\begin{tabular}{lcccccc} 
\toprule
Methods & Publication & Event Representation & IoU(\%)$\uparrow$ & ACC(\%)$\uparrow$ & $P_d$(\%)$\uparrow$ & $F_a(10^{-4})\downarrow$ \\ 
\midrule
RVT~\cite{Gehrig2023RVT} & CVPR 2023 & Voxel Grids & 65.16 & 72.26 & 82.00 & 352.41 \\ 
\rowcolor{TableCyan}
SAST~\cite{Peng2024SAST} & CVPR 2024 & Voxel Grids & 62.85 & 71.34 & 78.36 & 334.77 \\ 
\midrule
KPConv~\cite{Thomas2019KPConv} & ICCV 2019 & Points & 66.33 & 70.16 & 86.92 & 456.80 \\ 
\rowcolor{TableCyan}
RandLA-Net~\cite{Hu2020RandLANet} & CVPR 2020 & Points & 59.46 & 67.86 & 78.57 & 415.05 \\ 
COSeg~\cite{An2024COSeg} & CVPR 2024 & Points & 62.44 & 68.14 & 85.81 & \textbf{111.49} \\ 
\rowcolor{TableCyan}
EV-SpSegNet~\cite{Chen2025EVUAV} & ICCV 2025 & Points & 66.45 & 72.09 & 84.11 & 405.39 \\ 
CETUS~\cite{CETUS} & arXiv 2025 & Event Streams & 36.77 & 44.78 & 62.58 & 947.13 \\
\rowcolor{TableCyan}
\textbf{HLC$^2$} (Ours) & -- & Points & \textbf{70.00} & \textbf{73.55} & \textbf{88.05} & 371.96 \\
\bottomrule
\end{tabular}}
\vspace{0.5mm}
\end{table*}

\begin{table*}[t!]
\centering
\setlength{\tabcolsep}{14pt}
\renewcommand{\arraystretch}{1.1}
\caption{Cross-dataset comparison with state-of-the-art methods on the FRED-Seg test set. Models are trained on EV-Flying and directly evaluated on FRED-Seg without FRED-specific training.}
\vspace{-2mm}
\label{tab:sota_fred}
\resizebox{0.9\linewidth}{!}{
\begin{tabular}{lcccccc}
\toprule
Methods & Publication & Event Representation & IoU(\%)$\uparrow$ & ACC(\%)$\uparrow$ & $P_d$(\%)$\uparrow$ & $F_a(10^{-4})\downarrow$ \\
\midrule
RVT~\cite{Gehrig2023RVT} & CVPR 2023 & Voxel Grids & 42.43 & 60.47 & 56.21 & \underline{1093.76} \\
\rowcolor{TableCyan}
SAST~\cite{Peng2024SAST} & CVPR 2024 & Voxel Grids & \underline{47.58} & \underline{64.86} & 61.44 & \textbf{1032.81} \\
\midrule
KPConv~\cite{Thomas2019KPConv} & ICCV 2019 & Points & 38.58 & 51.47 & 60.96 & 1685.57 \\
\rowcolor{TableCyan}
RandLA-Net~\cite{Hu2020RandLANet} & CVPR 2020 & Points & 24.32 & 29.71 & 76.77 & 6164.41 \\
COSeg~\cite{An2024COSeg} & CVPR 2024 & Points & 29.76 & 42.89 & 44.28 & 1546.04 \\
\rowcolor{TableCyan}
EV-SpSegNet~\cite{Chen2025EVUAV} & ICCV 2025 & Points & 46.23 & 61.22 & 63.55 & 1170.69 \\
CETUS~\cite{CETUS} & arXiv 2025 & Event Streams & 32.02 & 33.48 & \textbf{90.62} & 6139.88 \\
\rowcolor{TableCyan}
\textbf{HLC$^2$} (Ours) & -- & Points & \textbf{63.51} & \textbf{69.90} & \underline{87.78} & 1446.46 \\
\bottomrule
\end{tabular}}
\vspace{0.5mm}
\end{table*}

\begin{table*}[t!]
\centering
\setlength{\tabcolsep}{6pt}
\renewcommand{\arraystretch}{1.2}
\caption{Computational efficiency and online latency on sparse and dense event streams sampled from FRED-Seg. Each set contains 10 recorded 8 s clips: fewer than 100K events per clip for the sparse set and 500K to 1M events per clip for the dense set. Input per inference denotes the temporal span or number of events supplied to each triggered model execution, depending on the scheduling strategy. Trigger frequency denotes how often the input scheduler launches model inference. Processing time is measured for a complete 8 s stream on an RTX 4090 GPU. Mean latency denotes the average response delay, including input scheduling delay and model execution time. $T_w$ denotes the window duration. We report the average values for each set.}
\label{tab:runtime_comparison}
\scriptsize
\resizebox{\textwidth}{!}{%
\begin{tabular}{llccccccccc}
\toprule
\multirow{2}{*}[-0.6ex]{Methods} & \multirow{2}{*}[-0.6ex]{Scheduling} & \multicolumn{2}{c}{Input per Inference} & \multicolumn{2}{c}{Trigger Frequency (Hz)} & \multicolumn{2}{c}{Processing Time (ms)$\downarrow$} & \multicolumn{2}{c}{Mean Latency (ms)$\downarrow$} \\
\cmidrule(lr){3-4}\cmidrule(lr){5-6}\cmidrule(lr){7-8}\cmidrule(lr){9-10}
 &  & Sparse Set & Dense Set & Sparse Set & Dense Set & Sparse Set & Dense Set & Sparse Set & Dense Set \\
\midrule
\rowcolor{TableCyan}
RVT~\cite{Gehrig2023RVT} & Fixed-duration & 33.3 ms & 33.3 ms & 30.0 & 30.0 & 2282.8 & 2731.4 & 26.2 & 28.7 \\
SAST~\cite{Peng2024SAST} & Fixed-duration & 33.3 ms & 33.3 ms & 30.0 & 30.0 & 3166.3 & 3368.5 & 29.9 & 31.1 \\
\rowcolor{TableCyan}
KPConv~\cite{Thomas2019KPConv} & Full-stream & 8 s & 8 s & 0.125 & 0.125 & 735.4 & 6186.2 & 4831.2 & 10148.8 \\
RandLA-Net~\cite{Hu2020RandLANet} & Full-stream & 8 s & 8 s & 0.125 & 0.125 & 110.9 & 1612.5 & 4206.6 & 5575.1 \\
\rowcolor{TableCyan}
COSeg~\cite{An2024COSeg} & Full-stream & 8 s & 8 s & 0.125 & 0.125 & 389.6 & 6984.7 & 4485.4 & 10947.3 \\
EV-SpSegNet~\cite{Chen2025EVUAV} & Full-stream & 8 s & 8 s & 0.125 & 0.125 & 37.5 & 255.4 & 4133.2 & 4218.0 \\
\rowcolor{TableCyan}
CETUS~\cite{CETUS} & Variable-rate & 172.9 events & 1009.9 events & 44.6 & 93.2 & 773.3 & 2341.7 & 26.5 & 65.0 \\
HLC$^2$ ($T_w=400$ ms) & Fixed-duration & 400 ms & 400 ms & 2.5 & 2.5 & 209.1 & 708.8 & 212.2 & 274.2 \\
\rowcolor{TableCyan}
HLC$^2$ ($T_w=50$ ms) & Fixed-duration & 50 ms & 50 ms & 20.0 & 20.0 & 1033.6 & 2136.4 & 32.4 & 64.5 \\
\bottomrule
\end{tabular}}
\vspace{0.5mm}
\end{table*}

\subsection{Implementation Details}
\label{subsec:implementation_details}

All experiments use the same HLC$^2$ architecture, in which the Mamba blocks are implemented using the official library\footnote{\url{https://github.com/state-spaces/mamba}}. Each event is represented by its normalized spatiotemporal coordinates $(x,y,t)$ for feature encoding. Each 8 s clip is divided into consecutive nonoverlapping windows of duration $T_w=400$ ms, unless otherwise specified.
HLC$^2$ processes these windows causally, so predictions for the current window depend only on the current events and the historical context from previous windows.

Models are trained from scratch on EV-UAV and EV-Flying for 50 epochs with a batch size of 1 using Adam and binary cross-entropy.
The initial learning rates are $10^{-3}$ and $10^{-4}$ for EV-UAV and EV-Flying, respectively, with a cosine annealing schedule and a minimum learning rate of $10^{-6}$.
For EV-Flying, the positive-class loss weight is set to 1.2 to alleviate foreground-background imbalance, while EV-UAV uses unweighted binary cross-entropy.

\subsection{Comparison with State-of-the-Art Methods}
\label{subsec:sota_comparison}

We compare HLC$^2$ with diverse methods covering six event representations, including event-count inputs~\cite{Liu2016SSD,Ren2017FasterRCNN,Carion2020DETR,Wang2024YOLOv10}, event frames~\cite{Su2023EMSYOLO,Luo2024SpikeYOLO}, group tokens~\cite{Peng2023GET}, voxel grids~\cite{Perot2020MegapixelEventDetection,Gehrig2023RVT,Peng2024SAST}, event streams~\cite{CETUS}, and point representations~\cite{Thomas2019KPConv,Hu2020RandLANet,An2024COSeg,Chen2025EVUAV}.

\vspace{1.5mm}
\noindent\textbf{EV-UAV.}
Table~\ref{tab:sota_evuav} presents the comparison on EV-UAV. Since foreground events account for only 3.21\% of all events, this benchmark strongly tests whether a method can capture sparse target evidence.
Methods~\cite{Liu2016SSD,Ren2017FasterRCNN,Carion2020DETR,Wang2024YOLOv10} based on accumulated event counts achieve IoU scores between 33.31\% and 48.61\%.
In contrast, methods~\cite{Thomas2019KPConv,Hu2020RandLANet,An2024COSeg,Chen2025EVUAV,CETUS} operating on event points or event streams achieve substantially higher IoU scores.
HLC$^2$ achieves the best IoU, ACC, and $P_d$ of 90.45\%, 94.47\%, and 95.18\%, respectively.
Compared with CETUS, HLC$^2$ improves IoU and $P_d$ by 4.05 and 3.36 percentage points, respectively, indicating more complete target-event recovery.
Although its false-alarm rate is higher than those of CETUS and EV-SpSegNet, the overall results show that it is effective for extremely sparse event-level segmentation.

\vspace{1.5mm}
\noindent\textbf{EV-Flying.}
Table~\ref{tab:sota_ev_flying} reports the results on EV-Flying, which extends the evaluation to natural flying objects beyond UAV-only scenes.
Although we filter hot pixels during preprocessing, residual noise remains in many EV-Flying samples, as shown in Fig.~\ref{fig:qualitative_main}.
HLC$^2$ achieves the highest IoU, ACC, and $P_d$, with an IoU of 70.00\%, compared with 66.45\% for EV-SpSegNet.
We observe that CETUS performs poorly on EV-Flying. A possible reason is that its global sequence modeling is sensitive to hot pixel noise, causing many persistent noisy events to be misclassified as foreground targets, as shown in Fig.~\ref{fig:qualitative_main}.
These results suggest that our approach remains effective under more diverse target categories and noisier outdoor event streams.

\vspace{1.5mm}
\noindent\textbf{FRED-Seg.}
Table~\ref{tab:sota_fred} presents cross-dataset evaluation results on FRED-Seg, where models trained on EV-Flying are directly evaluated on FRED-Seg.
HLC$^2$ obtains the best IoU of 63.51\%, outperforming the strongest baseline by 15.93 percentage points in IoU.
In contrast, RandLA-Net obtains a relatively high $P_d$ of 76.77\%, but its low IoU and ACC indicate weak foreground-background discrimination after cross-dataset transfer.
CETUS achieves the highest $P_d$ of 90.62\%, but its much higher $F_a$ indicates that the gain in recall is accompanied by substantially weaker background suppression. These results indicate that HLC$^2$ transfers more effectively than the compared baselines under the FRED-Seg cross-dataset protocol.

\vspace{1.5mm}
\noindent\textbf{Computational Efficiency and Online Latency.}
Besides segmentation accuracy, we evaluate each method in terms of computational efficiency, measured by the time to process a complete event stream, and online latency, measured by the response delay during stream processing.
We therefore report the following metrics in Table~\ref{tab:runtime_comparison}.
\textit{Trigger frequency} denotes how often the input scheduler launches model inference.
\textit{Processing time} denotes the time required to process all events in a given 8 s stream and produce their corresponding predictions.
\textit{Mean latency} measures the average time from the arrival of an event to the availability of its prediction, including the input scheduling delay and the model execution time of the corresponding inference.
To evaluate model behavior under different event densities, we construct sparse and dense subsets from FRED-Seg, each containing 10 recorded 8 s clips: fewer than 100K events per clip in the sparse subset and 500K to 1M in the dense subset.
This setting tests whether a method remains efficient when the event rate increases substantially.

As shown in Table~\ref{tab:runtime_comparison}, methods~\cite{Thomas2019KPConv,Hu2020RandLANet,An2024COSeg,Chen2025EVUAV} that process each complete stream as one input have low trigger frequencies and large mean latencies, especially on the dense set.
RVT~\cite{Gehrig2023RVT} and SAST~\cite{Peng2024SAST} infer more frequently and achieve low latency, but require substantially longer processing time for a complete stream.
CETUS~\cite{CETUS} provides the lowest latency on the sparse set and remains competitive on the dense set through variable-rate event input, but its processing time increases markedly for dense event streams.
HLC$^2$ with $T_w=400$ ms achieves the lowest processing time on both sets, although the longer window duration increases its mean latency.
Reducing the window duration to $T_w=50$ ms substantially lowers the mean latency, while maintaining lower dense set processing time than CETUS.
These results indicate a controllable trade-off in HLC$^2$: longer windows favor total computational efficiency, whereas shorter windows provide faster online response.

\subsection{Ablation Studies}
\label{subsec:ablation_studies}

We conduct ablation studies on EV-UAV to validate the core designs of HLC$^2$ and analyze the influence of important hyperparameters.
EV-UAV is used for all ablations because it provides native event-wise labels and contains the smallest and sparsest targets among the evaluated benchmarks.

\vspace{1.5mm}
\subsubsection{Effect of Core Components}
To analyze the contribution of the core components of HLC$^2$, we begin with a baseline containing only sparse 3D convolution and progressively add the proposed components until obtaining the full HLC$^2$ model.
Table~\ref{tab:ablation_main_components} presents the experimental results for different variants.

\begin{table}[t!]
\centering
\setlength{\tabcolsep}{1.5pt}
\renewcommand{\arraystretch}{1.2}
\caption{Ablation of the core components of HLC$^2$ on EV-UAV. The baseline uses only sparse 3D convolution (SubMConv3D).}
\label{tab:ablation_main_components}
\scriptsize
\resizebox{1.0\linewidth}{!}{%
\begin{tabular}{llcccc}
\toprule
 & Variant & IoU(\%)$\uparrow$ & ACC(\%)$\uparrow$ & $P_d$(\%)$\uparrow$ & $F_a(10^{-4})\downarrow$ \\
\midrule
\rowcolor{TableCyan}
1 & Baseline (sparse 3D convolution) & 66.54 & 89.70 & 71.58 & 95.52 \\
2 & + In-grid local Mamba (single scale) & 85.16 & 92.33 & 91.00 & 81.11 \\
\rowcolor{TableCyan}
3 & + Multi-scale ST grids & 87.68 & 93.93 & 92.39 & 64.46 \\
4 & + Grid-relative positional encoding & 88.53 & 93.68 & 93.59 & 47.83 \\
\rowcolor{TableCyan}
5 & + Temporal updating (cell-wise Mamba) & 89.98 & \textbf{94.63} & 94.43 & \textbf{45.15} \\
6 & + Spatial diffusion (full model) & \textbf{90.45} & 94.47 & \textbf{95.18} & 45.43 \\
\bottomrule
\end{tabular}%
}
\vspace{0.5mm}
\end{table}

The baseline uses only sparse 3D convolution to extract event-level features, achieving an IoU of 66.54\%. This result indicates that sparse convolution alone is insufficient to distinguish extremely sparse target events from background events.
Variant 2 introduces In-grid Local Mamba on a single local ST grid scale, increasing IoU from 66.54\% to 85.16\%.
Variant 3 extends this single-scale design to multi-scale local ST grids, allowing the model to capture local motion cues at complementary granularities and further increasing IoU to 87.68\%.
Variant 4 incorporates grid-relative positional encoding to preserve the relative event locations inside each grid, further increasing IoU to 88.53\%.
Taken together, these comparisons validate the multi-scale ST encoder for capturing local motion cues from sparse events.

Variant 5 further introduces cell-wise Mamba for temporal updating, in which the historical motion context is propagated temporally within aligned cells and then injected back into local event features. It increases IoU from 88.53\% to 89.98\% and reduces $F_a$ from $47.83$ to $45.15$. 
Variant 6 further introduces spatial diffusion to propagate historical motion context across neighboring cells, completing the full model. Compared with Variant 5, adding spatial diffusion further improves the IoU to 90.45\%. Together, Variants 5 and 6 highlight the importance of history-guided cue consolidation, where temporal updating and spatial diffusion jointly strengthen sparse target evidence.

\vspace{1.5mm}
\subsubsection{Effect of Combining Local ST Grid Scales}
We next examine whether different local ST grid scales provide complementary cues for tiny object segmentation.
Fine, medium, and coarse grids use stride vectors of $(24,24,100)$, $(48,48,200)$, and $(128,128,400)$ along the $(x,y,t)$ dimensions, respectively.
As shown in Table~\ref{tab:ablation_local_scale}, we evaluate all non-empty scale combinations while keeping the remaining model design unchanged, thereby isolating the effect of scale selection.

\begin{table}[t!]
\centering
\setlength{\tabcolsep}{4pt}
\renewcommand{\arraystretch}{1.1}
\caption{Effect of combining local ST grid scales on EV-UAV.}
\label{tab:ablation_local_scale}
\scriptsize
\resizebox{1.0\linewidth}{!}{%
\begin{tabular}{ccccccc}
\toprule
Fine & Medium & Coarse & IoU(\%)$\uparrow$ & ACC(\%)$\uparrow$ & $P_d$(\%)$\uparrow$ & $F_a(10^{-4})\downarrow$ \\
\midrule
\rowcolor{TableCyan}
\cmark &  &  & 89.47 & 94.46 & 94.07 & 48.59 \\
 & \cmark &  & 88.06 & 92.63 & 93.98 & 63.05 \\
\rowcolor{TableCyan}
 &  & \cmark & 86.62 & 91.62 & 93.51 & 83.25 \\
\cmark & \cmark &  & 90.15 & 94.51 & 94.81 & 44.45 \\
\rowcolor{TableCyan}
\cmark &  & \cmark & 90.13 & \textbf{94.89} & 94.37 & \textbf{43.08} \\
 & \cmark & \cmark & 88.54 & 92.42 & 95.08 & 74.15 \\
\rowcolor{TableCyan}
\cmark & \cmark & \cmark & \textbf{90.45} & 94.47 & \textbf{95.18} & 45.43 \\
\bottomrule
\end{tabular}%
}
\vspace{-3mm}
\end{table}

Among the single-scale variants, the fine grid achieves the highest IoU of 89.47\%, outperforming the medium and coarse grids by 1.41 and 2.85 percentage points, respectively.
This result indicates that fine-grained partitioning is essential for preserving sparse evidence from tiny objects.
However, the fine scale alone does not fully capture local motion patterns over wider spatiotemporal support.
Combining the fine grid with the medium or coarse grid improves IoU to 90.15\% and 90.13\%, respectively.
In contrast, combining only the medium and coarse grids obtains a lower IoU of 88.54\%, showing that larger scales cannot replace fine-scale evidence.
Using all three scales achieves the best IoU of 90.45\%, confirming the complementarity among different local ST grid scales.

\begin{table}[t!]
\centering
\setlength{\tabcolsep}{6.5pt}
\renewcommand{\arraystretch}{1.1}
\caption{Sensitivity to the window duration on the EV-UAV dataset.}
\label{tab:ablation_window_size}
\scriptsize
\resizebox{0.95\linewidth}{!}{%
\begin{tabular}{ccccc}
\toprule
\makecell{Window\\Duration (ms)} & IoU(\%)$\uparrow$ & ACC(\%)$\uparrow$ & $P_d$(\%)$\uparrow$ & $F_a(10^{-4})\downarrow$ \\
\midrule
\rowcolor{TableCyan}
25   & 89.37 & 93.23 & 95.18 & 50.45 \\
50   & 89.70 & 93.50 & \textbf{95.37} & 51.05 \\
\rowcolor{TableCyan}
100  & 90.11 & 94.39 & 94.78 & \textbf{40.43} \\
200  & 90.21 & 94.33 & 95.04 & 46.17 \\
\rowcolor{TableCyan}
300  & 90.08 & 94.27 & 94.98 & 46.33 \\
400  & \textbf{90.45} & \textbf{94.47} & 95.18 & 45.43 \\
\rowcolor{TableCyan}
800  & 89.95 & 94.42 & 94.74 & 54.01 \\
1600 & 89.76 & 93.75 & 95.22 & 64.10 \\
\bottomrule
\end{tabular}
}
\vspace{0.5mm}
\end{table}

\begin{figure*}[!t]
  \centering
  \includegraphics[width=0.85\textwidth]{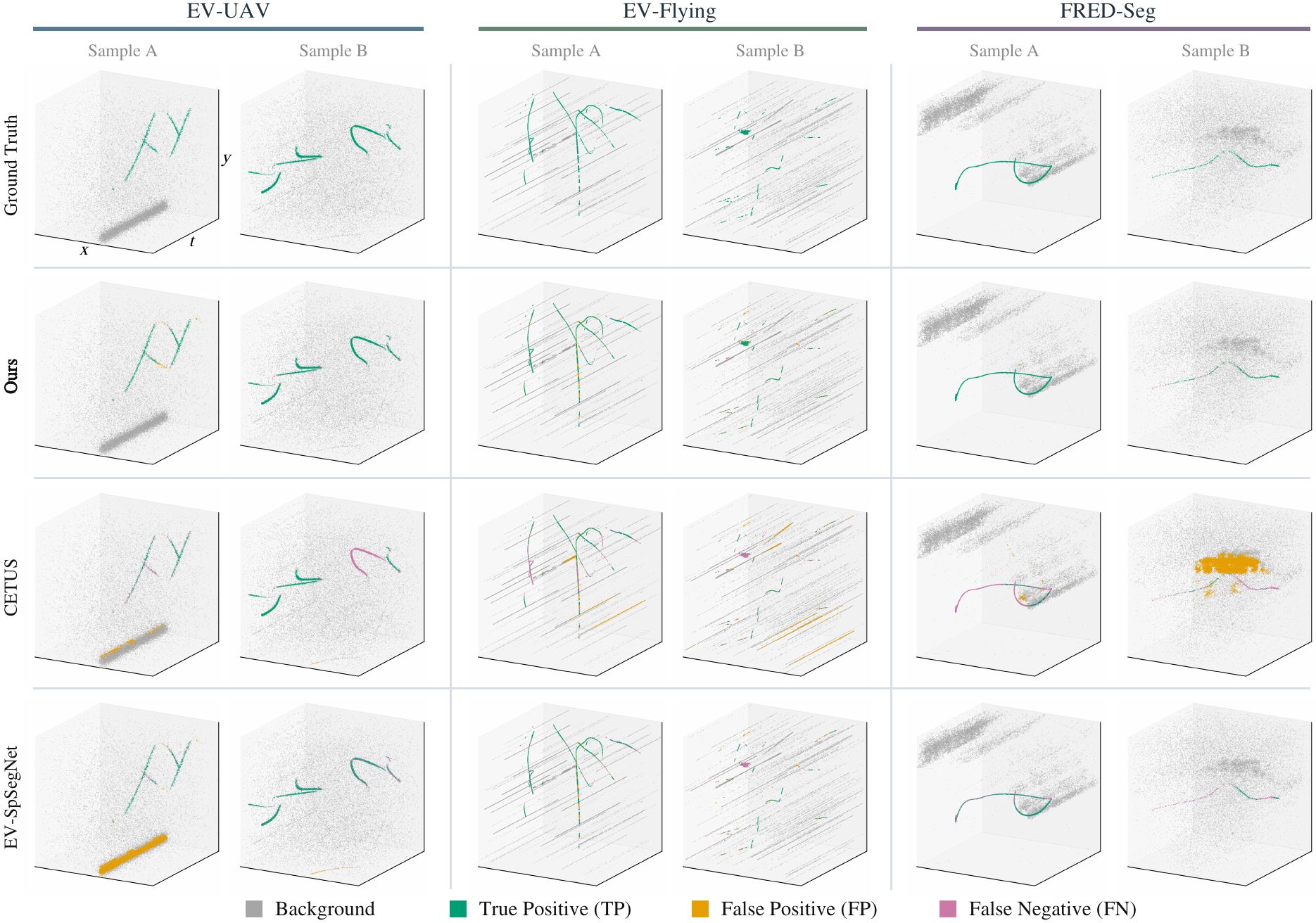}
  \vspace{-1.5mm}
  \caption{Qualitative comparison on EV-UAV, EV-Flying, and FRED-Seg. The predictions produced by HLC$^2$, CETUS, and EV-SpSegNet are presented in the normalized spatiotemporal event space. Compared with CETUS and EV-SpSegNet, HLC$^2$ segments the sparse target trajectories more accurately, producing fewer false positives and false negatives across these samples. In particular, CETUS is noticeably affected by residual hot pixel noise on EV-Flying, misclassifying events at several fixed hot pixel locations as foreground.}
  \label{fig:qualitative_main}
\end{figure*}

\begin{figure*}[!t]
  \centering
  \includegraphics[width=0.8\textwidth]{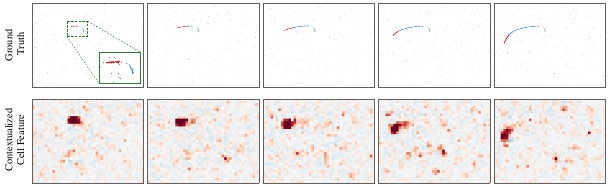}
  \vspace{-1.5mm}
  \caption{Visualization of contextualized cell features on EV-UAV. The top row shows the ground-truth target trajectory over five consecutive windows, where red points denote the current target segment, blue points denote historical target events, and gray points denote background events.
The bottom row visualizes the relative saliency derived from the feature energy of the contextualized cell feature map $C_m$ after spatiotemporal context propagation, in which warmer colors indicate higher relative feature energy. The saliency responses remain spatially aligned with the moving target, suggesting that $C_m$ retains target-aligned historical motion context before injection.}
  \label{fig:discussion_swc_temporal_feature}
\end{figure*}

\subsubsection{Sensitivity to Window Duration}

HLC$^2$ processes the event stream in a window-by-window causal manner.
The window duration $T_w$ determines both the temporal extent used for current-window local cue extraction and the frequency at which cell-wise Mamba updates the historical motion context.
We therefore evaluate window durations from 25 ms to 1600 ms while keeping the remaining model configuration unchanged.
As summarized in Table~\ref{tab:ablation_window_size}, IoU remains within 89.37\%--90.45\% over the entire range, showing that HLC$^2$ is not tied to a narrowly selected temporal extent.
A 400 ms window achieves the best IoU of 90.45\%, whereas 100 ms gives the lowest $F_a$ of 40.43.

\subsection{Visualization and Discussion}
\label{subsec:discussions_visualizations}

\subsubsection{Qualitative Comparison}
Fig.~\ref{fig:qualitative_main} presents qualitative comparisons among CETUS~\cite{CETUS}, EV-SpSegNet~\cite{Chen2025EVUAV}, and HLC$^2$ on the three benchmarks. The baselines exhibit different errors across datasets. On EV-UAV, CETUS misses substantial portions of the target trajectories, whereas EV-SpSegNet preserves more target events but responds incorrectly to dense background structures in Sample A. On EV-Flying, CETUS produces persistent foreground responses to the hot pixel noise. On FRED-Seg, CETUS generates pronounced false positives from background activity, particularly in Sample B, while EV-SpSegNet misses parts of the target trajectories. In comparison, HLC$^2$ provides a more favorable balance between target recovery and background suppression across these different conditions.

\subsubsection{Visualization of Context Propagation}

To illustrate how HLC$^2$ propagates historical context, Fig.~\ref{fig:discussion_swc_temporal_feature} visualizes the spatial distribution of the contextualized cell feature map $C_m$ over five consecutive windows.
The top row shows the ground-truth target trajectory, where red points denote target events in the current window and blue points denote those from previous windows.
The bottom row shows the relative saliency derived from the feature energy of $C_m$ at each spatial cell.
The high-energy regions remain spatially aligned with the target across the visualized windows, suggesting that $C_m$ retains historical motion context associated with the target trajectory.

\subsection{Extension to Event-level Instance Segmentation}
\label{subsec:trajectory_level_instance_aggregation}

\begin{figure}[!t]
  \centering
  \includegraphics[width=0.85\columnwidth]{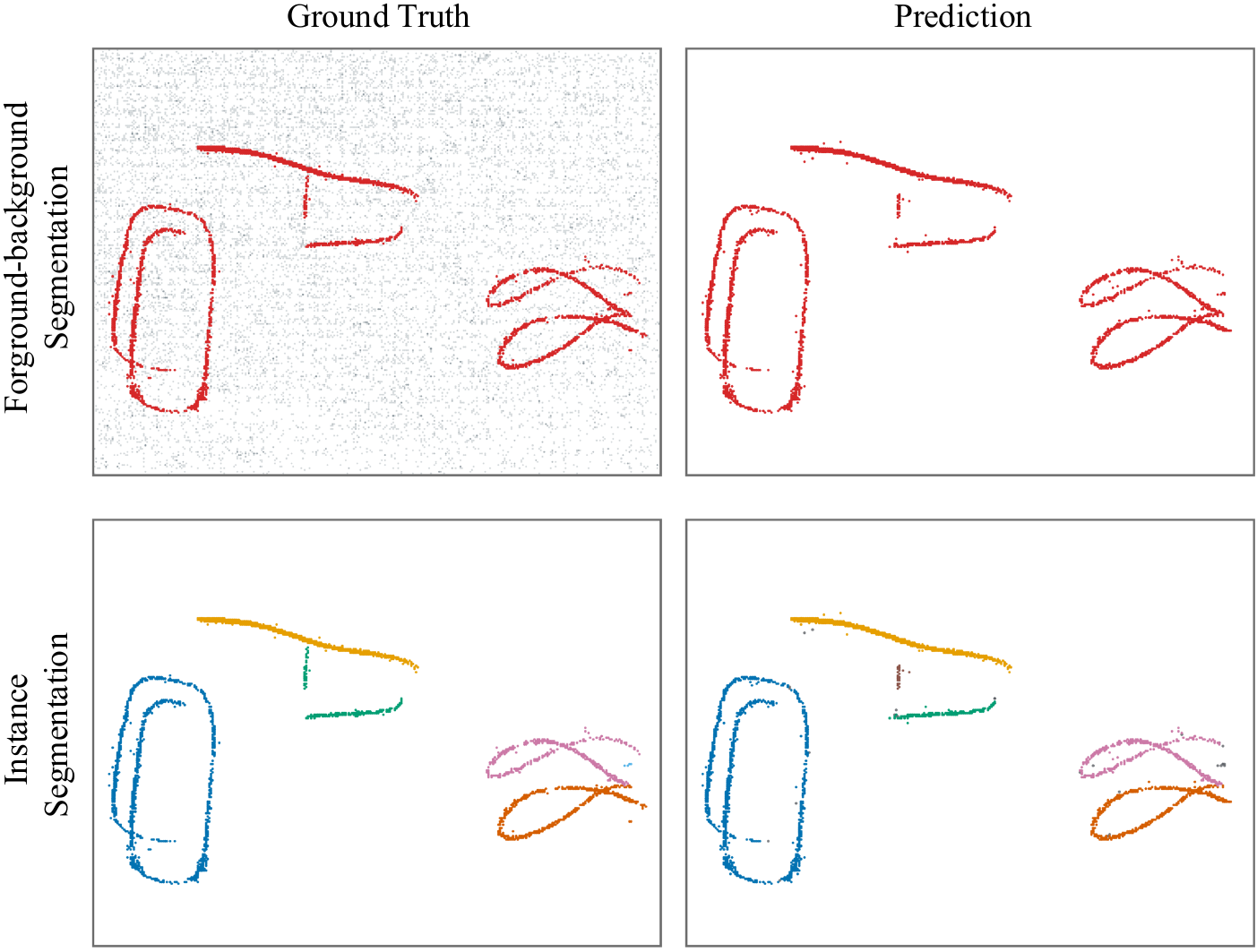}
 \caption{Qualitative evaluation of event-level instance segmentation on EV-UAV. The first row compares event-level foreground labels and predictions, while the second row compares ground-truth instance trajectories and the post-processed predictions. Different colors denote different instances, and prediction colors are matched to ground-truth instances only for visualization. In this example, the proposed aggregation recovers most of the annotated instance trajectories from the foreground prediction.}
  \label{fig:discussion_instance_segmentation}
\end{figure}

Although the main benchmark~\cite{Chen2025EVUAV} focuses on foreground segmentation, we further explore whether HLC$^2$ can support event-level instance segmentation through trajectory-level post-processing. We apply lightweight tracking-by-detection post-processing to group the foreground events predicted by HLC$^2$ into trajectory instances.
Specifically, foreground events are first grouped into local target regions within short temporal slices. These regions are then associated across time using motion prediction, spatial distance, and temporal gap.
Fig.~\ref{fig:discussion_instance_segmentation} visualizes one representative case.
The first row compares event-level foreground labels and predictions, whereas the second row compares ground-truth instance trajectories with the post-processed trajectories.
Different colors denote different instances, and prediction colors are matched to ground-truth instances only for visualization without modifying the predicted track identities.

We also quantitatively evaluate the predicted trajectory instances using event-level IoU computed within each clip. Predicted and ground-truth trajectories are matched one-to-one, with AP averaged over IoU thresholds from 0.50 to 0.95 at intervals of 0.05. $\mathrm{AP}_{50}$ and $\mathrm{AP}_{75}$ denote AP at IoU thresholds of 0.50 and 0.75, respectively.
Under this protocol, HLC$^2$ with post-processing achieves an AP of 54.43\%, with $\mathrm{AP}_{50}$ and $\mathrm{AP}_{75}$ of 76.56\% and 52.92\%, respectively. The lower $\mathrm{AP}_{75}$ score indicates that precise trajectory separation remains more challenging under the stricter overlap criterion.

\section{Conclusion}
\label{sec:conclusion}

In this paper, we presented HLC$^2$, a window-level causal framework for event-level tiny object segmentation under extreme foreground sparsity.
Guided by short-term spatial locality, HLC$^2$ models event dependencies within multi-scale spatiotemporal grids to capture local motion cues while reducing interference from distant events.
It further exploits long-term trajectory coherence by propagating historical motion context through cell-wise temporal updating and spatial diffusion, followed by position-aligned injection into event-level features.
HLC$^2$ achieves IoU scores of 90.45\%, 70.00\%, and 63.51\% on EV-UAV, EV-Flying, and FRED-Seg, respectively.
Further analyses demonstrate a controllable trade-off between stream-level processing time and online response latency.

\ifhascitations

\fi

\vfill

\end{document}